\pdfoutput=1
\documentclass[times]{TRR}
\setcitestyle{authoryear,round,semicolon,aysep={},yysep={,}}
\newcommand{\doi}[1]{\url{https://doi.org/#1}}

\usepackage{moreverb,url}
\usepackage[colorlinks,bookmarksopen,bookmarksnumbered,linkcolor=blue,citecolor=blue,urlcolor=blue]{hyperref}
\usepackage{graphicx}
\usepackage{booktabs}
\usepackage{tabularx}
\usepackage{array}
\usepackage{ragged2e}

\newcommand\BibTeX{{\rmfamily B\kern-.05em \textsc{i\kern-.025em b}\kern-.08em
T\kern-.1667em\lower.7ex\hbox{E}\kern-.125emX}}

\def\volumeyear{2026}

\usepackage{etoolbox}
\makeatletter
\patchcmd{\@maketitle}{\hbox{}\volumeyear, Vol.\ \volumenumber(\issuenumber) \startpage--\endpage\\}{}{}{\errmessage{Title block patch failed: volume line}}
\patchcmd{\@maketitle}{\hbox{}\copyright National Academy of Sciences:\\
Transportation Research Board \volumeyear\\}{\hbox{}\copyright\ The Author(s) \volumeyear\\}{}{\errmessage{Title block patch failed: copyright line}}
\patchcmd{\@maketitle}{DOI: 10.1177/ToBeAssigned}{DOI: 10.1177/03611981261502441}{}{\errmessage{Title block patch failed: DOI}}
\patchcmd{\ps@sagepage}{\journalname\ \volumenumber(\issuenumber)}{\journalname}{}{\errmessage{Running head patch failed}}
\makeatother

\newcolumntype{Y}{>{\RaggedRight\arraybackslash}X}
\newcolumntype{L}[1]{>{\RaggedRight\arraybackslash}p{#1}}

\begin{document}

\runninghead{Reihanian et~al.}

\title{From Chatbots to Traffic Controllers: The Evolution of Large Language Models in Transportation Systems Management and Operations}

\author{Iman Reihanian\affilnum{1} and Yunfei Hou\affilnum{1} and Guoyuan Wu\affilnum{2}}

\affiliation{\affilnum{1}School of Computer Science and Engineering, California State University, San Bernardino, USA\\
\affilnum{2}Electrical \& Computer Engineering Department, University of California, Riverside, USA}

\corrauth{Yunfei Hou, yunfei.hou@csusb.edu}

\begin{abstract}
Large language models are entering transportation along a trajectory from human-facing
interfaces toward operational decision support---a shift that changes the safety, latency, and governance
requirements at each step. This narrative review deliberately re-centers the LLM-in-transportation
conversation from the autonomous-vehicle research agenda onto the \emph{infrastructure-operator}
perspective: traffic-management workflows, signal operations, incident management, and freeway
operations where public-sector accountability and fail-safe defaults---not vehicle perception or
control---are the binding constraints.

We propose a three-role taxonomy---\textbf{Chatbot}, \textbf{Predictor}, and
\textbf{Controller}---organized by depth of operational coupling rather than by task domain, and argue
that each role is governed by a distinct safety doctrine (\textbf{epistemic}, \textbf{calibration}, and
\textbf{operational safety}, respectively) requiring different verification approaches. Across 66
reviewed studies, three structural tensions recur: probabilistic text generation against hard safety
constraints; attention-based architectures against spatiotemporal physics; and benchmark accuracy
against operational utility. Only two of the reviewed works report real-world deployment or operational
case-study evidence (vs. purely simulation or benchmark settings). This evidence base motivates a calibrated readiness
assessment by role: the Chatbot role is deployable now under epistemic-safety guardrails; the Controller
role belongs in constrained pilot mode with operator-in-the-loop oversight; the Predictor role most
needs continued methodological maturation before deployment. We close with an operationalized
safety-doctrine framework, an evidence-gap audit, and a research agenda for deployable TSMO systems.

\end{abstract}

\maketitle

% Accepted-manuscript notice required by the publisher: citation of the published version
\footnotetext[0]{\sagesf Iman Reihanian, Yunfei Hou, and Guoyuan Wu, From Chatbots to Traffic Controllers: The Evolution of Large Language Models in Transportation Systems Management and Operations, \textit{Transportation Research Record: Journal of the Transportation Research Board}, published online November 30, 2026. Copyright \copyright\ 2026 The Author(s). DOI: \href{https://doi.org/10.1177/03611981261502441}{10.1177/03611981261502441}.}

\section{Introduction}
\noindent At a red light in a modern city, automated control systems already decide when vehicles move, drawing
on sensor data, predictive models, and coordination logic. Recent advances in large
language models are now being explored as a new source of semantic reasoning and decision support
for these operational environments, where decisions depend on heterogeneous information and
procedural knowledge that traditional pipelines struggle to incorporate.

Transportation networks are managed not only
through long-term capital projects but also through real-time and near-real-time operational strategies.
Congestion, incidents, work zones, weather disruptions, planned events, and daily demand variability
create conditions that require continuous coordination across agencies, operators, and infrastructure
controllers. Within this context, Transportation Systems Management and Operations (TSMO) is widely
recognized as a framework for improving the performance, safety, and reliability of existing transportation
infrastructure through operational strategies such as traffic signal coordination, traveler information,
incident management, road weather management, work zone management, ramp management, variable
speed limits (VSL), and integrated corridor management \citep{FHWA2024TSMO}.

At the same time, the rapid emergence of foundation models---especially large language models
(LLMs)---has created a new class of tools that can interpret, summarize, and generate language at scale
while increasingly interfacing with structured data, tools, and multimodal inputs \citep{Yenduri2024GPTReview,YanLi2025GenerativeAIITS,Wandelt2024LLMIntelligentTransportationReview}.
Transportation has historically relied on structured data and physics- or queuing-inspired models, along
with optimization, simulation, and control. LLMs differ: they are trained primarily to predict and generate
sequences, and only secondarily adapted to structured spatiotemporal forecasting and decision support.
This creates both opportunity and risk.

The balance between opportunity and risk depends on
where the LLM sits in the operational pipeline. The opportunity dominates in chatbot-style use
(low operational coupling), where integration of heterogeneous knowledge---incident narratives, operator
logs, work-zone descriptions, policy constraints, procedural documents---can accelerate human workflows
without touching actuation. The risk dominates in controller-style use (high operational coupling), where
probabilistic generation meets the determinism, verification, and auditability requirements of
safety-critical infrastructure. The predictor role is the contested middle, where the architectural fit
between attention-based models and spatiotemporal physics is still unresolved (see Section~5.4.2).
This per-role asymmetry motivates the framework developed in this paper.

\textbf{Terminology and scope of ``LLM'' in this review.} Because the literature uses several overlapping
terms with different technical meanings, we adopt the following working definitions and indicate at each
citation which is intended. A \emph{transformer-based model} is any neural architecture built on the
transformer attention mechanism; transportation forecasters such as graph-attention or sequence
transformers fall here even without a language component. A \emph{large language model (LLM)} is a
transformer-based model pretrained on broad natural-language corpora at a scale sufficient to perform
general language tasks (e.g., GPT, Llama, and Claude families). A \emph{multimodal LLM} or
\emph{vision--language model} extends an LLM with image, video, or sensor encoders sharing its
representation space, enabling natural-language reasoning over non-textual inputs. A \emph{foundation
model} is the most general term---any large self-supervised model pretrained on broad data and adaptable
to many downstream tasks---of which LLMs and multimodal LLMs are subsets. We use \emph{generative
AI} loosely for systems whose primary output is generated content (text, code, images), reserving the more
specific terms above for technical claims.

For this synthesis, scope is restricted to LLMs and their multimodal extensions when applied to TSMO
workflows. Transformer-based predictors are included only when the cited work explicitly frames them as
part of the LLM/foundation-model lineage or substitutes pretrained-LLM components for traditional
encoders; purely architectural transformer forecasters are treated as historical background (Section~2.1)
rather than as evidence for an ``LLM'' role. Throughout, we distinguish \emph{LLM-enabled TSMO
decision support} (the focus of this review) from \emph{general AI for transportation operations} (the
broader umbrella that subsumes classical machine learning and reinforcement learning approaches not
adapted from LLMs).

The transportation literature is now expanding across multiple application areas, and surveys have begun
cataloging these developments~\citep{Shoaib2023SurveyFrontierAIFoundationLLMITS,Wandelt2024LLMIntelligentTransportationReview,YanLi2025GenerativeAIITS,YanEtAl2025LLMTrafficTransportationResearch}.
However, prior syntheses often mix diverse application domains and do not always make explicit
how LLM roles change as systems become increasingly coupled to operational decision cycles.

Recent reviews illustrate this: \citet{Nie2025LLM4TR} propose a four-role taxonomy
(LLM4TR) organizing large language models in transportation by output type---information processors,
knowledge encoders, component generators, and decision facilitators. \citet{KarimEtAl2025RoadwaySafetyReview}
synthesize LLM applications scoped to roadway safety and mobility, \citet{MahmudEtAl2025LLMITS}
survey integration across the broader ITS landscape, and \citet{DaEtAl2025GenAITransportation}
review generative AI from a transportation-planning perspective. Beyond academic syntheses, agency-led
activity is shaping the field as well: state Departments of Transportation in
California~\citep{CaltransAI2024} and Texas~\citep{TxDOTAI2024} have published AI strategic plans
covering generative methods, and the ASCE Transportation \& Development Institute convened a
170-participant workshop on generative AI in transportation~\citep{ASCE2025GenAIWorkshop}.

Our three-role framework is
complementary rather than competing with these: where LLM4TR cuts horizontally by what an LLM
produces, we cut vertically by how tightly an LLM-enabled system couples to TSMO operations---from
offline human interfaces (Chatbot), to soft-coupled prediction over historical or simulated data (Predictor),
to hard-coupled decision support inside operational control loops (Controller). The contribution is the
explicit operational-coupling axis, the TSMO scoping (excluding autonomous-vehicle perception/control),
and the resulting safety, latency, and governance constraints made visible at each role.
For TSMO, this distinction is essential: the difference between a conversational assistant and a component
that influences traffic signal timing is not incremental---it changes the required standards for reliability,
latency, security, accountability, and safety governance.

\textbf{Framing note:} In this paper, TSMO is treated as the application field spanning the end-to-end
operational pipeline (perception $\rightarrow$ prediction/planning $\rightarrow$ control/actuation).
The Chatbot, Predictor, and Controller roles describe complementary modes of LLM integration that
coexist in current practice rather than a strict temporal sequence; they are organizing categories for our
synthesis rather than separate application domains or fixed historical phases. We retain the title's
``evolution'' language as descriptive shorthand for the literature's broadening scope, not as a claim of
deterministic progression: chatbot-style interfaces, forecasting systems, and constrained decision-support
tools develop in parallel, and a single TSMO deployment may combine all three.

This paper provides a TSMO-centered narrative review and proposes a three-role framework describing
how LLMs are being used and evaluated in transportation operations:
\begin{enumerate}
\item Chatbot Role (Planning \& Interface): LLMs primarily provide natural-language interaction,
explanation, and workflow assistance for transportation analysis and operations documentation
\citep{Patil2024AIGenerativeAITransportation,Malaga2025SynergyGenerativeAIChatbots,Sarhan2025IntelligentAirTrafficControlNLP}.
\item Predictor Role (Modeling \& Forecasting): LLM/transformer-style architectures are adapted to
spatiotemporal forecasting and behavioral modeling, increasingly incorporating upstream perception
(e.g., vision--language models and multimodal LLMs) as an input layer to prediction
\citep{Mo2023LLMTravelBehaviorPrediction,Liu2024TravelBehaviorModeChoice,Liu2024SpatialTemporalLLM,Ren2024TPLLM}.
\item Controller Role (Operational Decision Support \& Constrained Control): LLMs contribute to
operational decision-making---most plausibly as constrained decision-support components integrated
with optimization or reinforcement learning and executed through validated control logic under safety
and latency constraints \citep{Singh2025RealTimeTrafficOptimizationLLMRL,MovahediChoi2025CrossroadsLLMTrafficControl,Lai2024LLMLight,Lee2024EdgeAISmartIntersection}.
\end{enumerate}

\textbf{Scope boundary:} This manuscript explicitly excludes autonomous driving and focuses on
infrastructure and network operations consistent with TSMO. When terms like ``controller'' are used, they
refer to TSMO decision and control workflows (e.g., traffic signal control, freeway management), not
vehicle automation. TSMO in this review covers primarily road-side operations (traffic
signal control, ramp metering, variable speed limits, freeway and incident management), with transit-side
operations (bus scheduling, transit-data interfaces) included where they fit the role taxonomy; freight,
rail, and air transportation are outside the present scope. Where adjacent-domain work
(e.g., air traffic control, logistics, freight-routing applications) is cited, it appears as a methodological
exemplar of an LLM pattern rather than as core operational evidence for road-side TSMO.

\textbf{Stakeholder scope.} Throughout this paper, ``operator'' refers primarily to traffic
management center (TMC) operations staff and traffic-signal engineers, whose real-time decisions and
information needs shape the deployment requirements discussed in Sections~5 and~6; ``agency'' refers
to public-sector transportation organizations (state DOTs, MPOs, transit authorities) whose governance
and procurement processes shape the institutional constraints. Where claims about operator workflows
appear without further qualification, the TMC-operator context is intended.

\subsection*{Contributions}
This synthesis advances three claims that distinguish it from prior LLM-in-transportation
reviews. First, it reframes the literature from the autonomous-vehicle agenda toward the
\emph{infrastructure-operator} perspective---a perspective in which public-sector accountability,
fail-safe defaults, and multi-agency coordination, not vehicle perception or vehicle control, are the
primary engineering and governance constraints. Second, it organizes the evidence not as a
developmental roadmap but as a \emph{taxonomy of coexisting deployment modes}: the Chatbot,
Predictor, and Controller roles address distinct operational needs and persist in parallel rather than
supersede one another. Third, it argues that each role is governed by a distinct \emph{safety
doctrine}---\textbf{epistemic safety} in the Chatbot role (a hallucinated procedure misleads an
operator under time pressure), \textbf{calibration safety} in the Predictor role (an overconfident
forecast misallocates response resources), and \textbf{operational safety} in the Controller role (a
constraint violation creates a real-world hazard)---and that the required engineering, evaluation, and
governance differ accordingly.

Concrete artifacts of the synthesis include:
\begin{itemize}
\item A role-based conceptual framework that clarifies how LLM functionality varies
as coupling to operational systems increases.
\item A synthesis of the technical enablers (spatiotemporal representations, multimodal perception
layers, prompting strategies, hybrid control integration) and operational constraints (safety-first
requirements, latency, reliability, governance).
\item A structured account of three open tensions the framework makes visible
(Section~5.4), each grounded in cited evidence rather than assertion.
\item An operationalized safety-doctrine framework (Section~5.4.4)
that specifies, for each of the three roles, the failure mode prevented, auditable verification criteria,
and recommended design patterns---usable for public-sector procurement and oversight rather than only
research description.
\item A TSMO-focused agenda for research and deployment, emphasizing constrained decision
support, evaluation protocols, and responsible AI management consistent with public-sector
obligations, with explicit attention to evidence gaps in the current literature (Section~6).
\end{itemize}

\begin{figure*}[!t]
\centering
\includegraphics{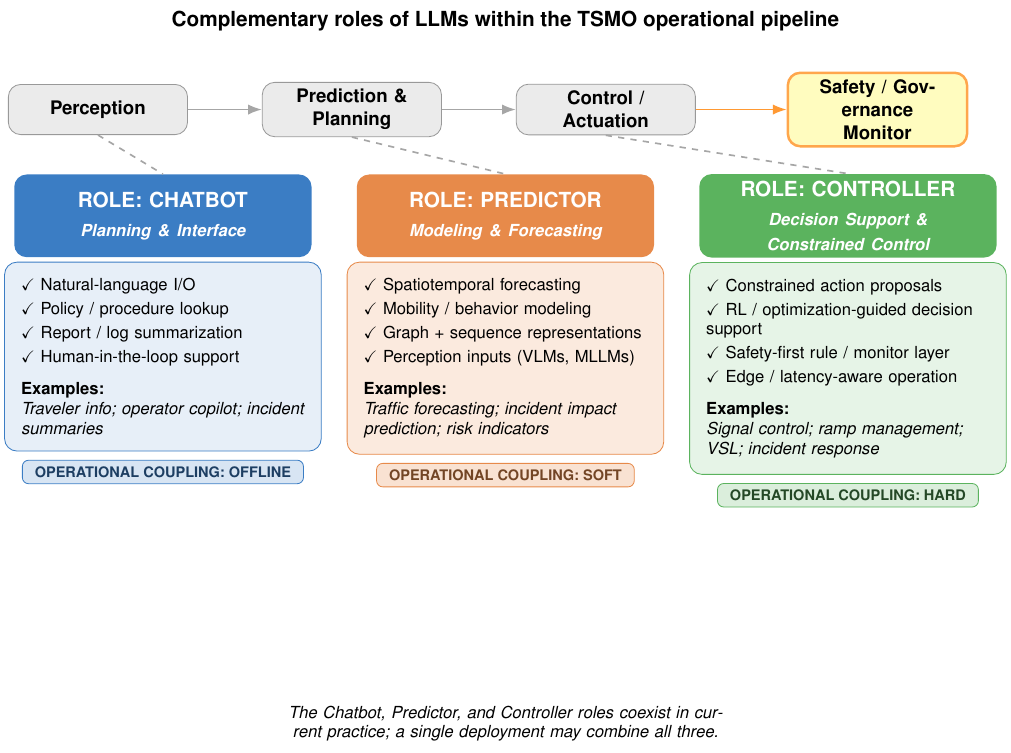}
\caption{Conceptual framework illustrating the three roles of large language models (LLMs) in
Transportation Systems Management and Operations (TSMO): natural-language interface support
(Chatbot), spatiotemporal modeling and forecasting (Predictor), and constrained operational decision
support integrated with validated control and actuation mechanisms (Controller). The three roles
coexist in current practice and a single deployment may combine all three. Perception is shown as an
upstream input layer that informs prediction and decision-making, while control and actuation remain
downstream execution stages subject to safety and operational constraints.\label{fig:framework}}
\end{figure*}

% --- Figure 1 callout required by TRR technical check ---
Figure~\ref{fig:framework} summarizes the conceptual framework used in this narrative review, illustrating the Chatbot, Predictor, and Controller roles within the TSMO operational pipeline.

\section{Literature Review and Related Work}

\subsection{AI in Transportation Operations Before Large Language Models}
\noindent Before LLMs, transportation operations research and practice relied on a progression of statistical
methods, classical machine learning, and then deep learning and reinforcement learning (RL) for
prediction and control. Deep learning approaches---especially convolutional neural networks (CNNs),
recurrent neural networks (RNNs), and later graph-based neural methods and transformer-style
architectures---enabled better modeling of spatial correlation (network topology) and temporal dynamics
(traffic regimes, periodicity, disruption propagation). Representative work includes hybrid deep learning for
traffic speed prediction \citep{Dai2024HybridTrafficSpeed}, spatiotemporal forecasting with multi-graph attention
\citep{Ke2023MultiGraphAttention}, and transformer-based traffic-flow prediction with graph fusion
\citep{Liu2024TrafficFlowTransformerMultiGraphFusion}. Related studies and reviews document broader ITS integration of sensing,
networking, and analytics that form the operational substrate for modern TSMO \citep{Musa2023SustainableTrafficManagementSmartCities,Zhao2024ApplicationAIITS,ZhangJing2025MLIntelligentTransportationSystematicReview,Thakur2025AIinTrafficManagementReview}.

For operational control, RL methods frame traffic management as sequential decision-making, enabling
learning-based policies for adaptive control under simulation and (more rarely) real deployments
\citep{Islam2025AIEnabledControl,Ramesh2025EnhancingITSVANETDeepReinforcement}. These approaches can optimize mobility-related objectives such as travel
time, queue lengths, and throughput.

However---consistent with operator practice and agency
norms---safety is the first priority in traffic operations. In realistic TSMO settings, mobility metrics are
optimized subject to safety and reliability constraints, including non-conflicting movement protection, safe
clearance intervals, pedestrian accommodation, fail-safe operation, and adherence to standards and
agency procedures. This hierarchy matters when positioning LLM-enabled systems: a tool that produces
plausible but incorrect actions is unacceptable when the cost of error is a public safety risk.

Despite progress, many pre-LLM systems were constrained by the kinds of information they could use.
Traditional pipelines typically rely on structured sensor data (counts, occupancies, speeds, travel times)
and struggle to incorporate heterogeneous operational knowledge, such as incident narratives, work zone
plans, after-action reports, operator logs, public information messages, and policy constraints. This is
precisely the gap LLMs appear able to reduce: they can act as a semantic bridge between unstructured
operational information and structured control workflows \citep{Wandelt2024LLMIntelligentTransportationReview,YanLi2025GenerativeAIITS}.

\subsection{Emergence of Generative AI and LLMs in Transportation (Chatbot Role)}
\noindent The earliest and most widespread transportation uses of LLMs treat them as conversational assistants.
Generative AI and LLM-based natural language processing have been proposed for traveler information,
ticketing, customer service, and query-based decision support \citep{Patil2024AIGenerativeAITransportation,Malaga2025SynergyGenerativeAIChatbots,Sarhan2025IntelligentAirTrafficControlNLP}. In professional workflows, LLMs assist with summarization of reports, drafting of operational
communications, and support for planning tasks.

More domain-specific studies examine LLMs in logistics and routing assistance \citep{Richey2023AILogisticsSupplyChain,Yu2024LLMLogisticsPathPlanning},
automated construction of scientific ontologies and decision-support knowledge \citep{Tupayachi2024AIPoweredOntologyFreight},
and multi-agent prompting frameworks for customized mobility analysis \citep{Yang2025SelfSupervisedMultiAgentLLMFramework}.
These systems are generally human-in-the-loop: the LLM can accelerate analysis and improve accessibility, but
its outputs are not directly coupled to operational actuation.

Recent transportation work expands chatbot applications toward operational interfaces. \citet{DevunuriLehe2025TransitGPT} build TransitGPT, a natural-language interface that translates
operator queries into Python over GTFS feeds, enabling agency staff to interrogate transit-network data
without writing code. \citet{Yu2025ModularAgents} demonstrate modular LLM agents conducting
transportation surveys and stakeholder interviews with completion rates exceeding human-administered
baselines, suggesting an emerging role in agency public-engagement workflows. \citet{Liu2025LLMAgentABM}
formalize an LLM-agent-based modeling framework where individual LLM agents stand in for travelers,
validated on an EV-charging planning case study. \citet{YanDaiNie2026PolicyAlignmentLLM}
apply LLMs to transportation policy alignment, illustrating chatbot-style use for policy-document
interpretation. \citet{WangEtAl2024TPGPT} introduce Traffic Performance {GPT}
({TP-GPT}), a real-time data-informed chatbot for transportation surveillance and management that
sits closer to the operations boundary while remaining a human-facing interface. Across these
examples, the LLM remains an interface or analytical assistant rather than an operational actuator.

Evaluation studies underscore why this boundary is important. LLMs can produce confident outputs that
are incomplete, inconsistent, or unsupported---especially when asked to generate formal constraints,
procedural requirements, or citations. In transportation planning contexts, model reliability varies by model
family and configuration, motivating explicit validation and cautious deployment \citep{Ying2025BeyondWordsEvaluatingLLMTransportationPlanning}. In
TSMO settings, where operator time is limited and decisions occur under pressure, an LLM's value
depends not only on its fluency but also on its ability to provide grounded, verifiable outputs aligned with
agency rules and operational realities.

\subsection{LLMs as Spatiotemporal and Behavioral Predictors (Predictor Role)}
\noindent A second line of work repurposes LLMs and related transformer architectures as predictive models by
treating transportation states and behaviors as sequential representations. \citet{Mo2023LLMTravelBehaviorPrediction} demonstrated
prompt-based approaches for travel behavior prediction, while \citet{Liu2024TravelBehaviorModeChoice} investigated whether
LLMs can capture human travel behavior patterns, including concerns about biases and representational
validity. In traffic-state forecasting, \citet{Liu2024SpatialTemporalLLM} proposed a spatial-temporal large
language model for traffic prediction, and \citet{Ren2024TPLLM} presented a framework based on pretrained
LLMs for traffic forecasting. Complementary surveys describe forecasting-oriented applications and
discuss how LLM-based methods may generalize under limited data or distribution shifts \citep{ZhangEtAl2025LLMMobilityAnalysisForecastingSurvey,YanEtAl2025LLMTrafficTransportationResearch}.

More recent work extends the predictor role in three directions. First, explainable behavioral prediction:
\citet{PengEtAl2025LCLLM} fine-tune an LLM with chain-of-thought reasoning for lane-change
intention and trajectory prediction, while \citet{LanEtAl2025TrajLLM} demonstrate pretrained
LLMs as backbones for vehicle trajectory prediction in mixed traffic (cited here as methodological
exemplars of LLM-as-predictor in mixed traffic, not as evidence for in-vehicle autonomous control, which
falls outside this review's scope). Second, foundation models for
mobility: \citet{QinEtAl2026FoundationalMobilityLLM} build a foundational individual-mobility
predictor on open-source LLMs, and \citet{WangEtAl2026LLMAgentsDrivingBehaviors} show
that LLM agents can partially mimic human driving behaviors, with notable bias toward aggressive driver
profiles---an explicit example of the calibration risks already noted for behavioral applications. Third,
multimodal and spatially-grounded forecasting: \citet{YangEtAl2025VisionLLMSTF} encode
traffic matrices as image sequences for vision-LLM forecasting, \citet{JeonEtAl2025STLINK}
inject road-network spatial priors directly into LLM attention, and \citet{LengEtAl2025TransLLM}
build a unified multi-task urban-transportation foundation framework. Operational examples in TSMO-relevant
domains include cross-city traffic-speed forecasting under abnormal weather~\citep{ShaoEtAl2026CrossCityForecastingLLM},
multiscale flow forecasting~\citep{XiaEtAl2026MultiscaleFlowLLM}, taxi demand prediction with limited
data~\citep{ChenEtAl2025TaxiSTLLM}, causal mobility prediction grounded in news-extracted human
intentions toward public events~\citep{YangEtAl2025CausalMob}, and multimodal-LLM-based accident
analysis over {V2X} infrastructure perception~\citep{WangEtAl2023AccidentGPT}, where the model
ingests vehicle--infrastructure data for predictive safety analytics (distinct from in-vehicle
autonomous control, which remains outside the scope of this review).

\textbf{Perception as an upstream layer.} In classical autonomy and control pipelines,
prediction does not operate in isolation; it is downstream of perception or scene understanding. In TSMO,
perception often involves fusing heterogeneous sources: loop detector streams, probe vehicle travel
times, CCTV imagery, work-zone documentation, weather feeds, and incident narratives. The rapid
growth of vision--language models and multimodal LLMs suggests a plausible architecture in
which multimodal perception produces structured operational features (incident type, lane blockage,
queue extent, abnormal behavior signatures) that feed Predictor-role forecasting and risk assessment.
While many transportation LLM studies begin with already-structured data, this upstream perception layer
is becoming increasingly important for operational realism and scalability \citep{Yenduri2024GPTReview,YanLi2025GenerativeAIITS}.

Within the Predictor role, the core scientific question is whether these models produce forecasts that are
not only accurate on average, but also robust across scenarios that matter operationally: incident onset,
heavy congestion breakdown, special events, weather disruptions, and work-zone capacity reductions.
Equally important is whether models provide uncertainty estimates or confidence bounds suitable for
risk-aware decision-making.

\subsection{LLMs in TSMO Decision Support and Constrained Control (Controller Role)}
\noindent In a classical operational pipeline, control and actuation are downstream of perception and
decision-making. For TSMO, actuation may involve signal timing changes, corridor coordination
parameters, ramp meter rates, variable speed limits, lane control signals, traveler information messages,
or operational response plans. The value of LLMs in this context is best framed not as ``free-form control,''
but as decision support under constraints: generating candidate actions, explaining tradeoffs, and
coordinating multi-step operational procedures while final actions are executed through validated control
logic and safety monitors.

Recent studies demonstrate movement in this direction. \citet{Singh2025RealTimeTrafficOptimizationLLMRL} integrated LLM reasoning with
reinforcement learning for traffic flow optimization and adaptive signal control, emphasizing context-aware
action selection. \citet{MovahediChoi2025CrossroadsLLMTrafficControl} explored LLMs in adaptive traffic signal
control using zero-shot chain-of-thought prompting and actor--critic frameworks, reporting performance
gains in simulation environments. Domain specialization is also emerging: \citet{Lai2024LLMLight}
introduced LLMLight, using a specialized backbone (``LightGPT'') as a traffic signal control agent,
illustrating how domain adaptation can improve generalization and interpretability relative to purely
generic prompting.

Operational feasibility is tightly linked to compute and latency. \citet{Lee2024EdgeAISmartIntersection} showed an edge AI-based smart
intersection for signal coordination, highlighting practical constraints that any LLM-enabled operational
system must confront: inference time, resilience to connectivity loss, and integration with existing
controller hardware and traffic management center workflows.

Recent work suggests the controller role is moving toward operational scale. \citet{ZouEtAl2025TrafficR1}
train a 3B-parameter LLM with two-stage agentic reinforcement learning for traffic signal control and
report production deployment claims affecting tens of thousands of drivers daily, providing rare evidence
of real-world rather than simulation-only operation. \citet{Yuan2025CoLLMLight} extend
LLM-based signal control to network-wide cooperation across multiple intersections via a structured
spatiotemporal graph and complexity-aware reasoning depth. \citet{FuEtAl2026LLMUniversalTSC}
propose an LLM-driven universal signal-control policy generalizing across intersection geometries and
flow regimes. Beyond signal control, \citet{GrigorevEtAl2025IncidentResponse} build an
operational benchmark of real-world traffic-incident-management responses---variable message signs,
lane closures, dispatch decisions---and evaluate frontier LLMs against expert-aligned response plans,
grounding the controller role in FHWA-style TIM workflows. \citet{LiEtAl2026BusSchedulingLLM}
demonstrate LLM-empowered decision generation for transit operations (interlining bus scheduling),
broadening the controller role beyond traffic signals into multi-modal operational decisions. Tooling that
supports this shift is also emerging: \citet{GuoEtAl2025TRAgent} build a closed-loop research
agent (TR-Agent) that proposes, codes, and evaluates traffic-model improvements, while \citet{Jeong2025AgentSUMO}
translate plain-language policy objectives into executable SUMO simulation scenarios---a natural-language
interface to control experimentation.

While signal control receives much of the attention, a TSMO-oriented view emphasizes that the
``controller role'' can also manifest as:
\begin{itemize}
\item Incident management decision support: synthesizing incident narratives, suggesting diversion
messaging, coordinating response sequences, and predicting clearance impacts.
\item Freeway operations support: summarizing congestion patterns, recommending ramp
management or VSL strategies, and coordinating corridor-level actions.
\item Road weather and work zone operations: integrating forecasts, work schedules, and operational
policies to produce structured action plans and public messaging guidance.
\end{itemize}

These expansions align with agency practice: TSMO is multi-strategy and multi-agency, and successful
decision support must coordinate humans, policies, and infrastructure systems rather than optimize a
single control knob.

\subsection{Cross-Cutting Frameworks and Open Challenges}
\noindent Multiple surveys position LLMs as frontier AI components of next-generation ITS
\citep{Shoaib2023SurveyFrontierAIFoundationLLMITS,Wandelt2024LLMIntelligentTransportationReview,YanLi2025GenerativeAIITS,YanEtAl2025LLMTrafficTransportationResearch}. \citet{Hussein2025LLMUrbanMobility} discuss adoption levels and
integration pathways, including deployment constraints in mobile and networked environments.
More targeted recent reviews narrow the scope further: \citet{Nie2025LLM4TR} propose the
LLM4TR taxonomy of four LLM roles in transportation; \citet{KarimEtAl2025RoadwaySafetyReview}
focus on roadway safety and mobility; \citet{MahmudEtAl2025LLMITS} survey ITS-wide
integration; \citet{LiuEtAl2025TRIP} introduce the TRIP foundation framework; \citet{LingQinMa2026KGConstructionReview}
review knowledge-graph construction in transportation; \citet{DaEtAl2025GenAITransportation}
survey generative AI from the planning perspective; and \citet{MaksoudEtAl2025LLMTransportReview}
provide a bibliometric analysis. The present synthesis differs from these in restricting scope to TSMO
operations and in organizing the evidence by operational-coupling depth rather than output type or
application domain.

Substantial challenges recur across this literature---reliability and
hallucination~\citep{Ying2025BeyondWordsEvaluatingLLMTransportationPlanning}; latency and edge-deployment
constraints~\citep{Lee2024EdgeAISmartIntersection}; bias and
fairness~\citep{Liu2024TravelBehaviorModeChoice}; governance and
accountability~\citep{YanLi2025GenerativeAIITS,Hussein2025LLMUrbanMobility}; and security against
adversarial inputs and data-integrity failures in connected
environments~\citep{Zohir2025AccidentAwareTrafficManagementV2X}---each of which we develop in
Section~5.3 with reference to specific design responses, and most of which surface as one of the
three structural tensions in Section~5.4.

\section{Methods: Narrative Review and Conceptual Synthesis Protocol}

\subsection{Review Objective}
\noindent This study uses a narrative review methodology aimed at conceptual synthesis rather than exhaustive
enumeration. The objective is to clarify how LLMs' roles are differentiating within transportation operations, and
to provide a TSMO-centered organizing framework that can guide research and deployment.

\subsection{Literature Search Strategy}
\noindent A targeted literature search (2023--early 2026) was performed across major digital libraries and indexing
platforms commonly used in transportation and AI research (e.g., IEEE Xplore, ACM Digital Library, TRID,
Scopus, and arXiv). Search queries combined model-centric terms (``large language model,'' ``LLM,''
``foundation model,'' ``generative AI,'' ``GPT'') with TSMO- and operations-relevant terms (``traffic
operations,'' ``traffic signal control,'' ``incident management,'' ``ramp management,'' ``variable speed limit,''
``traffic forecasting,'' ``mobility modeling,'' ``intelligent transportation systems''). Recent transportation and AI
surveys were used for backward citation tracing to identify representative works and emerging trends
\citep{Shoaib2023SurveyFrontierAIFoundationLLMITS,Wandelt2024LLMIntelligentTransportationReview,YanLi2025GenerativeAIITS,YanEtAl2025LLMTrafficTransportationResearch}.

\subsection{Inclusion and Exclusion Criteria}
\noindent Studies were included if they met at least one of the following:
\begin{enumerate}
\item LLMs/foundation models used as natural-language interfaces or workflow assistants in
transportation-related contexts.
\item LLM/transformer approaches applied to spatiotemporal prediction, traffic forecasting, or mobility
behavior modeling relevant to operations.
\item LLM reasoning integrated into operational decision or control workflows relevant to TSMO (e.g.,
traffic signal control, safety assessment interventions, edge intersection coordination).
\end{enumerate}

Studies were excluded if they were purely conceptual without technical grounding, unrelated to
transportation systems, or focused on domains outside the paper's scope. Importantly, autonomous
driving is excluded from the scope of this review.

\noindent\textbf{Quality and maturity criteria.} Peer-reviewed journal and conference papers
were preferred and constitute the majority of the included corpus. Preprints (e.g., arXiv, Research
Square) were retained only when they presented technically substantive contributions to one of the
three roles in mid- to late-2025---a period during which a large portion of the most recent
LLM-in-TSMO work has not yet completed peer review---and are flagged as preprints in the bibliography.
Government and standards-body reference documents were included only where needed to define
operational concepts (e.g., TSMO itself), not as research evidence.

\subsection{Analytical Procedure}
\noindent Selected studies were analyzed qualitatively along three dimensions:
\begin{itemize}
\item Functional role of the model: interface assistant, predictor, or constrained decision-support
controller.
\item Coupling to operational workflows: offline, soft coupling (simulator/historical data), or hard
coupling (operational decision loop).
\item Architectural characteristics: spatiotemporal representation, multimodality/perception integration,
prompting strategies, RL/optimization integration, and edge feasibility.
\end{itemize}

\subsection{Search yield, screening, and quality of the synthesized evidence}
\noindent While this work is a narrative review rather than a full systematic review, we summarize the
descriptive statistics of the corpus to make the screening process transparent. The search strategy in
Section~3.2 returned approximately 1{,}000--1{,}500 records across the five sources, with substantial
cross-source overlap. After de-duplication and removal of records that were clearly outside the
transportation context (e.g., generic LLM benchmarks, computer-vision work without transportation
grounding), roughly 700--900 records remained. Title-and-abstract screening against the inclusion
criteria in Section~3.3 reduced this pool to approximately 150--200 candidates. Full-text review further
narrowed the candidate pool, and reverse-citation tracing through the surveys cited in Section~3.2
identified additional relevant works not surfaced by the initial keyword search. The final synthesis corpus
comprises 66 research items.

\paragraph{Quality tiers.} Of the 66 included research items: 44 are peer-reviewed journal articles
(67\%), 6 are peer-reviewed conference papers (9\%), 1 is a peer-reviewed book chapter (2\%), and
15 are preprints (23\%, ranging from 2023 through 2025 and flagged in the bibliography). Among journal venues,
included items appear in \emph{Transportation Research Record}, \emph{Transportation Research Part
C: Emerging Technologies}, \emph{IEEE Transactions on Intelligent Transportation Systems},
\emph{IEEE Transactions on Intelligent Vehicles}, \emph{Communications in Transportation Research},
\emph{Artificial Intelligence for Transportation}, \emph{ACM Computing Surveys}, \emph{Knowledge-Based
Systems}, \emph{Nature Communications}, \emph{Public Transport}, and other established outlets in
the transportation, ITS, and AI communities. Conference papers are drawn from venues including
KDD, CIKM, IEEE MDM, IEEE ITSC, and IEEE ICCA. Note that the bibliography contains five additional
entries not counted as research evidence: the FHWA TSMO definition, the California state GenAI
initiative portal, the TxDOT AI Strategic Plan, and the ASCE generative-AI workshop reference
(government, agency, and workshop documents used to ground operational claims in Section~5.3.5),
plus one outside-domain methodological reference (\citealt{ZengEtAl2023AreTransformersEffective})
cited in Section~5.4.2 for the broader deep-learning critique of transformer attention.

\begin{figure*}[!t]
\centering
\includegraphics{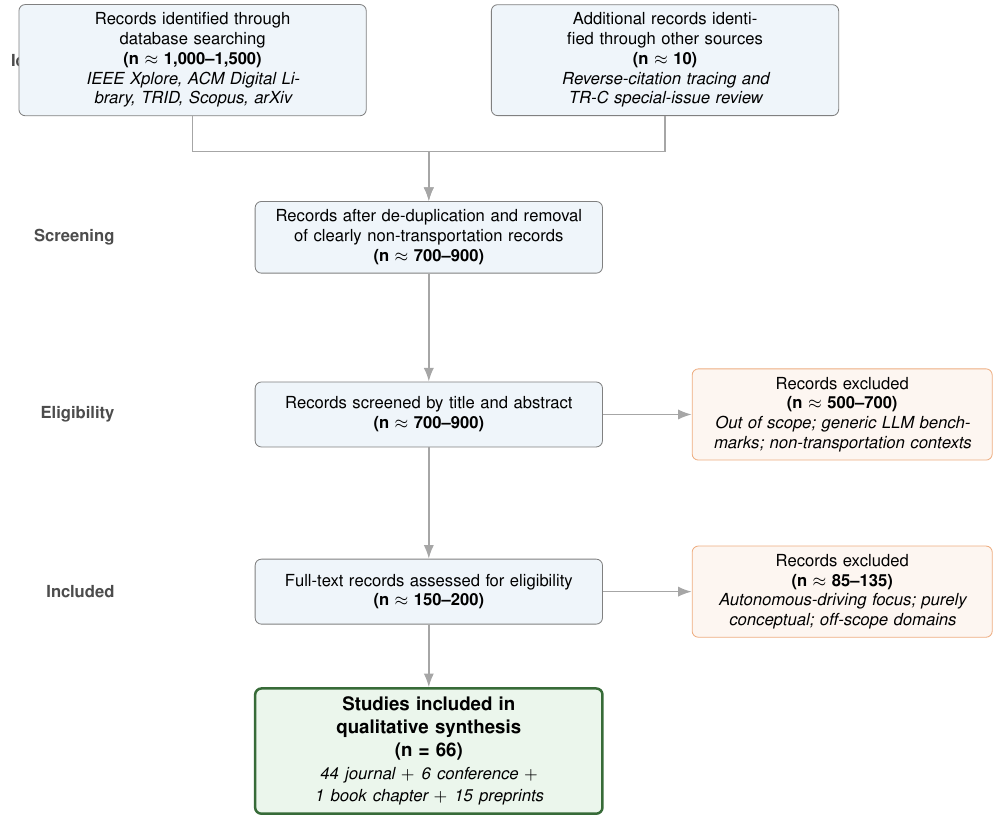}
\caption{Screening and inclusion flow for the synthesis corpus, following a PRISMA-style structure
adapted for narrative review. Counts at upper stages are approximate ranges; the final corpus
(n=66) is exact. Five additional bibliography entries (the FHWA TSMO definition, California state
GenAI initiative portal, TxDOT AI Strategic Plan, ASCE generative-AI workshop reference, and Zeng
et al. 2023 outside-domain methodological reference) are included in the bibliography but are not
counted as research evidence.\label{fig:prisma}}
\end{figure*}

\paragraph{Representative-work selection.} Because the LLM-in-transportation literature has
expanded rapidly and many studies repeat similar architectural patterns, this synthesis explicitly
highlights ``representative works'' rather than enumerating every record returned by the search. A
study was treated as representative if it satisfied at least one of the following: (i) it introduced or
substantially advanced a methodology that is now commonly referenced in subsequent work (e.g.,
LLMLight as an early specialized signal-control backbone); (ii) it is published in a recognized venue
and provides an operationally relevant contribution to one of the three roles (Chatbot, Predictor,
Controller); (iii) it reports operational rather than purely simulated evidence---rare but valuable, for
example production-deployment claims; or (iv) it is a peer-reviewed survey that helps establish or
differentiate the framework's positioning relative to prior work. The corpus is intentionally weighted
toward peer-reviewed and operationally oriented works while retaining technically substantive
preprints that capture the most recent advances at the time of writing. Figure~\ref{fig:prisma}
summarizes the screening flow visually.

\subsection{Limitations}
\noindent Narrative reviews prioritize conceptual coherence; they do not claim completeness.
Three specific limitations should be acknowledged. (i)~The search was English-language
only, which may underrepresent work published in Chinese, Korean, and other languages active in the
LLM-in-transportation field. (ii)~The publication cutoff for inclusion captured papers available through 2026 online-first and
journal accepted-papers listings as of the search date; work appearing in 2027 or later, or
later 2026 papers not yet visible in journal accepted-papers indexes, is not represented here.
(iii)~The classification of corpus papers by role (Chatbot, Predictor, Controller, Cross-cutting) was
performed by the author team; an independent cross-coding by a second reviewer was not conducted,
and approximate counts in Section~3.5 and the corresponding evidence tables in Section~4
should be read with this caveat. The synthesis is intended to be a pragmatic organizing framework
for TSMO-centered research and deployment.

\section{Results: Evidence Across the Three Roles}
\noindent The reviewed literature supports a coherent broadening of LLM roles in TSMO: LLMs are used as
human-facing language interfaces, as predictive models for spatiotemporal forecasting, and, increasingly,
as constrained decision-support components within operational control workflows. These roles are
not mutually exclusive and frequently coexist within the same deployment. Table~\ref{tab:tsmo-evolution}
summarizes representative evidence and operational considerations.

\begin{figure*}[!t]
\centering
\includegraphics{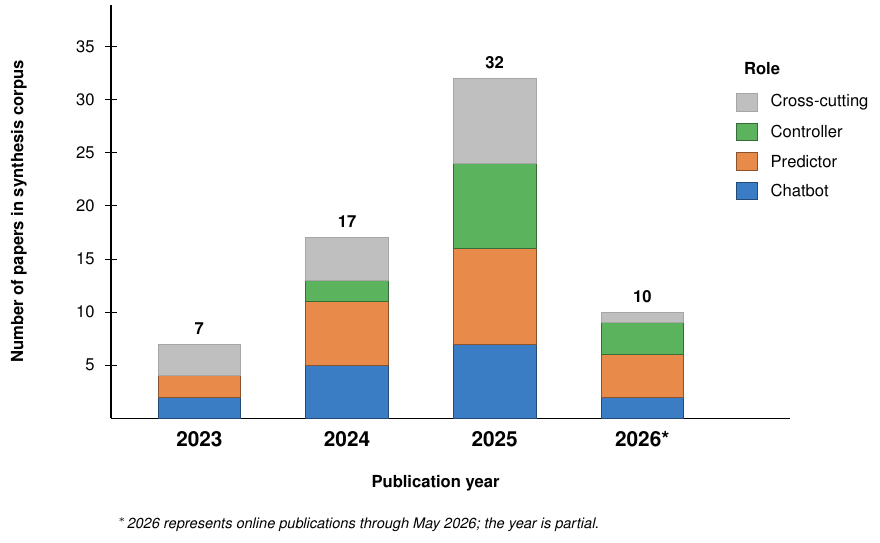}
\caption{Distribution of the synthesis corpus (n=66; see Table~\ref{tab:corpus-stats}) by
publication year and role. Counts are author classifications. The 2024$\rightarrow$2025 increase
is most pronounced for the Controller role (approximately fourfold), with the Predictor role also
expanding substantially. The 2026 column captures publications online through May 2026 and is
therefore a partial year.\label{fig:yearrole}}
\end{figure*}

Table~\ref{tab:corpus-stats} additionally summarizes the quantitative distribution of the
reviewed corpus across roles and venue types, and highlights that only a small fraction of works
report evidence beyond simulation or benchmark settings---itself a finding that shapes the future-research
agenda in Section~6. Table~\ref{tab:systems-overview} provides a consolidated per-system view of
fifteen representative LLM-in-TSMO systems---their generative components, evaluation settings, and
reported maturity---to serve as a quick-reference for readers tracking specific deployments and to
make two patterns visible: most systems remain at the research-prototype or simulation-evaluation
stage, and the diversity of backbones (general-purpose models, domain-adapted backbones, hybrid
LLM+RL frameworks) indicates that the field has not converged on a dominant architectural choice.
Figure~\ref{fig:yearrole} visualizes the corpus by publication year and role: the Controller role in
particular shows approximately fourfold growth between 2024 and 2025, consistent with the controller-role
analysis in Section~5.4.

\subsection{Chatbot Role: Planning and Operations-Oriented Applications}
\noindent Rather than re-survey the chatbot-role studies introduced in Section~2.2, this
subsection synthesizes three operational patterns the literature establishes when LLMs are used as
human-facing interfaces and analytical assistants in transportation. First, the immediate operational
value concentrates in document-heavy agency workflows: operator training and knowledge retrieval
(procedures, checklists, standards), rapid synthesis of incident and event narratives, drafting of
public-facing traveler-information messages and internal coordination notes, and conversion of
heterogeneous text into structured operational summaries (affected lanes, expected duration,
recommended response steps). Second, applications are safest and most feasible when they remain
explicitly human-in-the-loop, with the LLM serving as an analytical assistant rather than an authority.
Third, the binding constraints are reliability and grounding---the failure mode that Section~5.4.4 names
\emph{epistemic safety}. TSMO environments rarely allow a system to ``guess'' policy; outputs must be
traceable to sources or validated rules, which is why retrieval-augmented generation, source-citation
requirements, and refuse-on-uncertainty protocols (Table~\ref{tab:safety-doctrines}) are the design
patterns that move chatbot-role systems toward deployment.

\subsection{Predictor Role: Modeling-Oriented Applications}
\noindent Rather than re-survey the predictor studies introduced in Section~2.3, this subsection synthesizes
three operational patterns the literature establishes when LLMs and LLM-derived components are
adapted to spatiotemporal and behavioral prediction. First, LLMs and pretrained-LLM encoders can
capture mobility regularities and produce forecasts competitive with task-specific deep-learning baselines,
particularly under data scarcity or distribution shift. Second, behavioral applications expose calibration
and bias risks that aggregate accuracy metrics do not fully capture; mode choice and travel-behavior
studies show that LLM-style prompting can encode socio-demographic skew. Third, operational utility
depends on coupling the predictor with upstream perception (multimodal LLMs interpreting imagery and
narrative inputs) and with downstream uncertainty communication, since TSMO decisions hinge on event
interpretation as much as on average-case accuracy.

Operationally, the Predictor role matters because many TSMO decisions depend on short-term forecasts:
queue growth, travel-time reliability degradation, shockwave propagation, and expected incident impacts.
The multimodal-perception coupling identified in pattern (iii) above places the Predictor
role within a broader pipeline: perception modules interpret imagery and narrative inputs, predictors
forecast network evolution, and the controller layer (Section~5.5) proposes actions.

The most important research gaps for Predictor-role operational readiness include:
\begin{itemize}
\item Forecast performance under rare events and distribution shifts (incidents, extreme weather,
special events).
\item Uncertainty communication (credible intervals, confidence metrics) and decision-centric
evaluation.
\item Bias and representational validity across socio-demographic contexts \citep{Liu2024TravelBehaviorModeChoice}.
\end{itemize}

\subsection{Controller Role: Decision and Actuation-Oriented Applications in TSMO}
\noindent Rather than re-survey the controller-role studies introduced in Section~2.4, this subsection
synthesizes three operational patterns the literature establishes when LLMs are integrated into TSMO
decision cycles. First, simulation-based signal control demonstrates that LLM reasoning can improve
performance over heuristic baselines when combined with reinforcement learning or actor--critic
frameworks---but the evidence base is still overwhelmingly simulation-only, with production deployment
remaining rare. Second, domain specialization (specialized backbones, fine-tuning on traffic-control
corpora) consistently improves generalization and interpretability over generic prompting, suggesting
that production deployments will require domain-adapted rather than off-the-shelf models. Third, edge
feasibility---inference latency, connectivity resilience, integration with existing controller
hardware---constrains the architectural choices available to deployers, often dictating hierarchical
designs in which the LLM contributes higher-level strategy while deterministic logic handles low-level
timing changes.

From a TSMO perspective, the Controller role should be defined as constrained decision support. The
LLM can propose strategies, compare tradeoffs, and generate structured action sets, but actuation must
be enforced through validated rules, safety constraints, and operator governance. This is consistent with
the ``safety-first'' operational doctrine and with the realities of agency accountability.

% --- Table callout required by TRR technical check (immediately before the table) ---
Table~\ref{tab:tsmo-evolution} summarizes representative applications, coupling modes, and operational constraints across the Chatbot, Predictor, and Controller roles.

\begin{table*}[!t]
\footnotesize\sf\centering
\setlength{\tabcolsep}{3pt}
\caption{The Chatbot, Predictor, and Controller Roles of LLMs in TSMO Operations: From Interface Support to Constrained Decision Support\label{tab:tsmo-evolution}}
\begin{tabularx}{\textwidth}{L{0.07\textwidth} L{0.12\textwidth} L{0.10\textwidth} Y Y Y L{0.21\textwidth} Y}
\toprule
Role & System function & Coupling to operations & Typical data inputs & Typical outputs & Representative tasks & Representative studies (all cited) & Key operational constraints\\
\midrule
Chatbot (Planning \& Interface) &
Natural-language interaction; summarization; workflow support &
Offline / human-in-the-loop &
Policies, manuals, operator logs, incident narratives, user queries &
Draft plans; explanations; structured summaries; message templates &
Traveler info support; policy/procedure retrieval; operator query response; agency knowledge synthesis &
\citep{Patil2024AIGenerativeAITransportation,Malaga2025SynergyGenerativeAIChatbots,Sarhan2025IntelligentAirTrafficControlNLP,Richey2023AILogisticsSupplyChain,Yu2024LLMLogisticsPathPlanning,Tupayachi2024AIPoweredOntologyFreight,Yang2025SelfSupervisedMultiAgentLLMFramework,Ying2025BeyondWordsEvaluatingLLMTransportationPlanning}\citep{DevunuriLehe2025TransitGPT,Yu2025ModularAgents,Liu2025LLMAgentABM,YanDaiNie2026PolicyAlignmentLLM} &
Grounding and citation reliability; hallucination risk; auditability; privacy and data governance\\
\addlinespace
Predictor (Modeling \& Forecasting) &
Spatiotemporal and behavioral prediction using LLM/transformer representations &
Soft coupling (historical data / simulators) &
Time-series sensors; probe speeds; network topology; event descriptors; (increasingly) multimodal perception outputs &
Forecasts; risk indicators; scenario generation; uncertainty estimates (when available) &
Traffic flow/speed forecasting; travel behavior modeling; long-horizon predictions; resilience analysis &
\citep{Mo2023LLMTravelBehaviorPrediction,Liu2024TravelBehaviorModeChoice,Liu2024SpatialTemporalLLM,Ren2024TPLLM,Ke2023MultiGraphAttention,Liu2024TrafficFlowTransformerMultiGraphFusion,Wang2024ShortTermPredictionUrbanTrafficFlow,ZhangEtAl2025LLMMobilityAnalysisForecastingSurvey}\citep{PengEtAl2025LCLLM,LanEtAl2025TrajLLM,QinEtAl2026FoundationalMobilityLLM,YangEtAl2025VisionLLMSTF,JeonEtAl2025STLINK,LengEtAl2025TransLLM,ShaoEtAl2026CrossCityForecastingLLM,XiaEtAl2026MultiscaleFlowLLM,ChenEtAl2025TaxiSTLLM,YangEtAl2025CausalMob} &
Robustness under incidents/weather/events; representational fidelity; bias/fairness; uncertainty communication\\
\addlinespace
Controller (Decision Support \& Constrained Control) &
Context-aware decision support integrated with optimization/RL; generates candidate actions and rationales &
Hard coupling to decision workflows; actuation via validated logic &
State estimates + forecasts; operational rules; constraints; incident context; operator goals &
Action proposals; parameter suggestions; prioritized response plans; explainable rationale &
Adaptive traffic signal strategy selection; corridor coordination proposals; incident response option sets; safety intervention suggestions &
\citep{Singh2025RealTimeTrafficOptimizationLLMRL,MovahediChoi2025CrossroadsLLMTrafficControl,Lai2024LLMLight,Lee2024EdgeAISmartIntersection,ZhaoEtAl2025SafeTrafficCopilot}\citep{ZouEtAl2025TrafficR1,Yuan2025CoLLMLight,FuEtAl2026LLMUniversalTSC,GrigorevEtAl2025IncidentResponse,LiEtAl2026BusSchedulingLLM,GuoEtAl2025TRAgent,Jeong2025AgentSUMO} &
Safety-first constraint enforcement; latency/compute limits; monitoring and fallback; cybersecurity; human oversight\\
\bottomrule
\end{tabularx}
\end{table*}

\begin{table*}[!t]
\small\sf\centering
\caption{Approximate distribution of the synthesized literature across roles, venue types, and the
operational-evidence base. Counts are author classifications and sum to 66 distinct research items
(the bibliography contains five additional entries not counted as corpus research evidence: FHWA,
Caltrans, TxDOT, ASCE workshop, and one outside-domain methodological reference cited for the
broader deep-learning critique in Section~5.4.2).
``Operational evidence'' counts works that report real-world deployment or operational case-study
evaluation rather than purely simulated or benchmark settings.\label{tab:corpus-stats}}
\begin{tabular}{lrrrr}
\toprule
Role & Total & Peer-reviewed & Preprint & Operational evidence \\
\midrule
Chatbot (interface, decision support) & 16 & 14 & 2 & 0 \\
Predictor (forecasting, behavioral modeling) & 21 & 15 & 6 & 0 \\
Controller (decision/actuation in TSMO) & 13 & 8 & 5 & 2 \\
Cross-cutting (surveys, methods) & 16 & 14 & 2 & --- \\
\midrule
\textbf{Total (deduped)} & \textbf{66} & \textbf{51} & \textbf{15} & \textbf{2} \\
\bottomrule
\end{tabular}
\end{table*}

\begin{table*}[!t]
\small\sf\centering
\caption{Representative {LLM}-in-{TSMO} systems organized by role, generative components,
evaluation setting, and reported maturity. The aim is a quick-reference landscape view rather than
an exhaustive listing; each system is also cited in its corresponding role section (\S2.2--\S2.4).
The table makes two patterns visible: (i)~most systems remain at the research-prototype or
simulation-evaluation stage, with a single production-deployment claim (Traffic-{R1}) that has not
been independently verified; (ii)~the diversity of backbones and architectural choices indicates that
the field has not yet converged on a dominant pattern, supporting the multi-architecture deployment
discussion in \S5.2.\label{tab:systems-overview}}
\begin{tabularx}{\textwidth}{L{0.14\textwidth} L{0.09\textwidth} Y Y L{0.14\textwidth}}
\toprule
System & Role & Generative components / approach & Evaluation setting & Reported maturity\\
\midrule
TransitGPT \citep{DevunuriLehe2025TransitGPT} & Chatbot & {GPT}-4o and Claude-3.5-Sonnet; translates NL queries into Python over {GTFS} feeds & 100-task benchmark with expert ground truth & Open-source framework \\
\addlinespace
TP-GPT \citep{WangEtAl2024TPGPT} & Chatbot & {GPT}-based chatbot fused with real-time traffic-data streams & Case study; {TMC}-integrated demonstration & Demonstration \\
\addlinespace
TR-Agent \citep{GuoEtAl2025TRAgent} & Chatbot / tooling & Closed-loop LLM agent that proposes, codes, and evaluates traffic-model improvements & Reproduces and improves classical {IDM}, {MOBIL}, {LWR} & Open-source research tool \\
\addlinespace
LC-LLM \citep{PengEtAl2025LCLLM} & Predictor & {Llama-2-13B} + {LoRA} fine-tuning + chain-of-thought reasoning & highD dataset; reports 17.7\%/64.4\%/66.1\% gains over baselines & Research prototype \\
\addlinespace
TPLLM \citep{Ren2024TPLLM} & Predictor & Pretrained {LLM} as forecasting backbone & Multiple traffic-prediction datasets & Research prototype (preprint) \\
\addlinespace
Traj-LLM \citep{LanEtAl2025TrajLLM} & Predictor & Pretrained {LLM} backbone with Mamba state-space integration & Vehicle-trajectory benchmarks in mixed traffic & Research prototype \\
\addlinespace
ST-LINK \citep{JeonEtAl2025STLINK} & Predictor & Modified {LLM} attention with road-network spatial priors & Multiple spatiotemporal forecasting datasets & Research prototype ({CIKM} 2025) \\
\addlinespace
Foundational mobility model \citep{QinEtAl2026FoundationalMobilityLLM} & Predictor & Open-source {LLMs} adapted to individual mobility prediction & Individual-mobility benchmarks & Research prototype \\
\addlinespace
LLMLight \citep{Lai2024LLMLight} & Controller (signals) & Specialized backbone (LightGPT) trained for signal control & CityFlow microsimulation & Research prototype \\
\addlinespace
Traffic-R1 \citep{ZouEtAl2025TrafficR1} & Controller (signals) & {Qwen2.5-3B} + two-stage agentic reinforcement learning & Production-deployment claim affecting 55{,}000+ drivers/day & Reported production deployment (not independently verified) \\
\addlinespace
CoLLMLight \citep{Yuan2025CoLLMLight} & Controller (signals) & Multi-LLM cooperative agents over a structured spatiotemporal graph & Network-wide microsimulation & Research prototype \\
\addlinespace
AcrossLight \citep{FuEtAl2026LLMUniversalTSC} & Controller (signals) & {LLM}-driven universal signal-control policy & Cross-intersection simulation & Research prototype \\
\addlinespace
TIM Benchmark \citep{GrigorevEtAl2025IncidentResponse} & Controller (incident management) & Evaluation harness across {GPT}-4o, Grok-2, Gemini 1.5 Pro & Real-world {TIM} operator actions as ground truth & Public benchmark dataset \\
\addlinespace
SafeTraffic Copilot \citep{ZhaoEtAl2025SafeTrafficCopilot} & Controller (safety) & Adapted {LLM} for trustworthy safety assessments and interventions & Safety case studies & Research prototype \\
\addlinespace
AgentSUMO \citep{Jeong2025AgentSUMO} & Tooling (cross-role) & Agentic {LLM} framework that translates plain-language objectives into {SUMO} scenarios & Seoul and Manhattan network case studies & Research prototype \\
\bottomrule
\end{tabularx}
\end{table*}

\section{Discussion: Enablers, Barriers, and a TSMO Deployment View}

\subsection{What changed: from language interfaces to operational semantics}
\noindent The Chatbot, Predictor, and Controller roles within TSMO reflect distinct modes of what
transportation systems can ``compute'' from heterogeneous information. The three roles coexist in
current practice and a single deployment may combine all of them: each role addresses a different
operational need rather than marking a different stage of maturity. In the Chatbot role, the LLM is
primarily an interface: it increases accessibility and accelerates human workflows. In the Predictor role,
the model begins to encode spatiotemporal structure and behavioral regularities, turning mobility into a
sequence modeling problem \citep{Mo2023LLMTravelBehaviorPrediction,Ren2024TPLLM}. In the Controller role, the model's output
has operational consequences: it influences decisions that can affect safety, delay, emissions, and equity
outcomes.

This shift also changes what ``good performance'' means. In a chatbot, helpfulness,
clarity, and epistemic grounding are the binding requirements; in a predictor, predictive accuracy and
calibration become binding; in an operational controller, the bar additionally includes reliability under
stress, safety-constraint compliance, transparency, latency, cybersecurity, and governance.

\subsection{Architectural enablers for TSMO-relevant LLM systems}

\subsubsection{Spatiotemporal representation and network topology}
\noindent Transportation is not just time series; it is time series on networks. The success of graph-based and
multi-graph approaches in forecasting illustrates how topology matters \citep{Ke2023MultiGraphAttention,Liu2024TrafficFlowTransformerMultiGraphFusion}. LLM-style architectures adapted to traffic prediction similarly must encode spatial structure, either
through graph embeddings, structured tokenization schemes, or hybrid encoders
\citep{Liu2024SpatialTemporalLLM,Ren2024TPLLM}. This is especially important for corridor management and integrated corridor operations,
where local actions propagate network-wide.

\subsubsection{Perception and multimodal grounding as upstream reality}
\noindent Pipeline placement matters in operations. Many TSMO decisions depend on interpreting real-world
observations: camera feeds, images, narratives, and weather alerts. If predictor models start only from
clean structured features, they miss the hardest part of reality: converting messy signals into structured
state. As multimodal LLMs become more available, they can plausibly serve as perception layers that
convert raw incident reports, CCTV snapshots, or work zone plans into structured operational features.
In this paper, perception is treated as an upstream enabling layer feeding Predictor and Controller roles
rather than as a separate ``era'' \citep{Yenduri2024GPTReview,YanLi2025GenerativeAIITS}.

\subsubsection{Reasoning strategies and structured outputs}
\noindent Studies in adaptive signal control explore prompting strategies (including chain-of-thought styles) and
hybrid actor--critic architectures to improve decision quality \citep{MovahediChoi2025CrossroadsLLMTrafficControl}. However, in
safety-critical environments, ``reasoning'' must be operationalized in verifiable form: structured outputs,
constraint checks, and auditable decision logs. For deployable TSMO systems, it is generally more
important that outputs be structured and checkable than that they resemble human narratives.

\subsubsection{Domain specialization and model ecosystems}
\noindent Domain-adapted models such as LLMLight \citep{Lai2024LLMLight} demonstrate that
specialization improves performance and interpretability over generic prompting. This supports a broader engineering
pattern: rather than using one monolithic LLM for everything, agencies may deploy model
ecosystems---smaller or specialized models for forecasting, incident summarization, message generation,
and decision support---coordinated within a governance framework.

\subsection{Core barriers to operational deployment in TSMO}

\subsubsection{Reliability, hallucination, and truth maintenance}
\noindent Transportation operations require correctness. LLM hallucination---confident generation of incorrect
content---poses a direct risk to operational decision support \citep{Ying2025BeyondWordsEvaluatingLLMTransportationPlanning}. Even when LLMs are used
only as advisors, they can mislead operators if outputs are not grounded. Operationally, this motivates
design patterns such as retrieval augmentation, tool-based verification, and ``show your sources'' behavior
\citep{YanLi2025GenerativeAIITS}, as well as strict scope-limiting prompts and constrained output schemas.

\subsubsection{Latency and edge feasibility}
\noindent Real-time traffic operations often have short deadlines. Intersection control decisions and incident
response triage can require rapid updates. Edge-based deployments illustrate that compute constraints
are real and can drive architectural choices \citep{Lee2024EdgeAISmartIntersection}. A TSMO controller role therefore often
implies either (a) smaller models on the edge, (b) hierarchical architectures where the LLM provides
higher-level strategy guidance while deterministic logic executes low-level timing changes, or (c) hybrid
cloud-edge workflows where real-time loops do not depend on cloud inference.

\subsubsection{Safety-first constraint enforcement}
\noindent The most important constraint is safety. Agency control systems must ensure non-conflicting movements,
safe clearances, and compliance with operational standards. LLM-based decision support must therefore
be treated as suggestion generation, while enforcement requires formal constraints and fail-safe
mechanisms. This is consistent with safety-first operational doctrine: control and actuation should remain
downstream, executed via validated logic.

\subsubsection{Bias, fairness, and socio-demographic representational risk}
\noindent Mobility modeling is not neutral. Predictive models can encode biases (e.g., car-centric assumptions) and
may underrepresent certain populations or travel modes. Behavioral validity and bias issues have been
highlighted in LLM-based travel behavior modeling \citep{Liu2024TravelBehaviorModeChoice}. In TSMO decision support,
fairness is not a peripheral concern: operational policies (rerouting, traveler messaging, work-zone
prioritization) can distribute benefits and burdens unevenly across communities.
Regional transit-equity analysis illustrates how service provision can be evaluated alongside
demographic disadvantage and racial composition \citep{CollinsEtAl2023TransitEquity}. Such measures
offer a starting point for assessing the distributional consequences of LLM-assisted operational
recommendations.
Concrete failure modes include: LLM-driven diversion routing that redirects through-traffic
through historically disadvantaged neighborhoods when optimization objectives weight only travel-time
and queue metrics; LLM-generated traveler-information messages deployed in English only, excluding
limited-English-proficiency populations from incident or work-zone notifications; and behavioral
predictors trained on private-vehicle data that underestimate transit-dependent populations, whose
needs then drop out of the resulting forecasts and operational recommendations. Mitigation requires
explicit fairness constraints in the optimization layer, multilingual output requirements at the chatbot
layer, and corpus-level representativeness checks during predictor-role training---each of which can
be expressed as auditable criteria in the safety-doctrine framework of Table~\ref{tab:safety-doctrines}.

\subsubsection{Governance, accountability, and institutional adoption}
\noindent Public agencies operate within accountability frameworks that require traceability, documentation, and
defensible decisions. This means model deployment must include operational governance: logging,
performance monitoring, incident review processes, escalation protocols, and clear allocation of
responsibility. Surveys emphasize governance and maturity pathways as essential for real deployment
\citep{Hussein2025LLMUrbanMobility,YanLi2025GenerativeAIITS}.
These institutional challenges predate LLM deployment: research on intersection-management
cybersecurity identified gaps in local-government preparedness, staffing, and vendor accountability
\citep{HouCollinsVanWart2022IntersectionCybersecurity}. LLM integration should therefore account for
existing agency capacity and responsibility arrangements.
Concrete agency-level governance instruments are beginning to appear: the State of
California's Generative AI initiative includes Caltrans pilot projects on vulnerable roadway user safety
and traffic mobility insights~\citep{CaltransAI2024}, and the Texas Department of Transportation has
published an Artificial Intelligence Strategic Plan covering FY 2025--2027~\citep{TxDOTAI2024}. These
documents illustrate that public-sector governance for LLM and generative-AI deployment is starting
to be defined at the state-DOT level, not only at the research-community level.

\subsection{Three structural tensions the framework makes visible}

\noindent The three-role taxonomy clarifies three structural tensions that pervade the
LLM-in-TSMO literature and that any deployable system must resolve at the architectural level rather
than through prompting or scale.

\subsubsection{Probabilistic text generation vs.\ hard safety constraints}

LLMs are pretrained to maximize the likelihood of generating plausible text and are
post-trained (through reinforcement learning from human feedback, instruction tuning, and related
methods) to shape outputs toward desired behaviors---but neither pretraining nor post-training provides
\emph{formal guarantees} that outputs satisfy operational constraints. A signal-control LLM that
proposes a phase plan may have been post-trained to produce safety-conscious outputs, yet whether
the specific proposed plan satisfies phase-conflict, clearance-interval, and pedestrian-call requirements
must still be checked downstream by a deterministic verifier. The Controller role therefore
cannot rely on the LLM to enforce safety; safety must be enforced by validated rule layers, constraint
checks, or runtime monitors~\citep{GrigorevEtAl2025IncidentResponse,Lee2024EdgeAISmartIntersection}.
Even at the Chatbot role this tension recurs: a hallucinated procedure passed to an operator under
time pressure is operationally equivalent to a control hazard, even though no actuation has
occurred~\citep{Ying2025BeyondWordsEvaluatingLLMTransportationPlanning}. The tension is fundamental:
it does not appear eliminable by better prompting or larger models alone, and requires architectural
separation between LLM-generated proposals and the execution path. This is why the reference architecture in Section~5.5
isolates LLM reasoning from actuation rather than placing the LLM in the control loop.

\subsubsection{Sequence/attention architectures vs.\ spatiotemporal physics}

The Predictor role is the most exposed to this tension. LLMs and their close
relatives---transformer-based predictors and foundation models for time series---inherit an architectural
bias toward sequential token relationships, while transportation dynamics are governed by physical
conservation laws, network topology, and shockwave propagation that do not naturally factor into
attention patterns. In the broader deep-learning literature, the assumption that
transformer attention is the right inductive bias for long-horizon time-series forecasting has been
challenged: \citet{ZengEtAl2023AreTransformersEffective} showed that simple linear
baselines can match or outperform several published transformer architectures on standard
forecasting benchmarks---a result that does not refute attention universally but does suggest the
inductive-bias question is not settled and motivates hybrid and physics-informed alternatives. The transportation-specific response has followed three directions:
graph encoders feeding LLM heads~\citep{Liu2024SpatialTemporalLLM,Ren2024TPLLM}; explicit
spatial-prior injection into LLM attention~\citep{JeonEtAl2025STLINK}; and multimodal vision-LLM or
foundation-model architectures~\citep{YangEtAl2025VisionLLMSTF,LengEtAl2025TransLLM,QinEtAl2026FoundationalMobilityLLM}.
Despite these advances, the literature has not yet established when LLM-based predictors materially
outperform task-specific graph-neural-network or physics-informed baselines on the operational metrics
TSMO actually depends on (incident-onset detection, rare-event recall, decision-centric utility). The
Predictor role should therefore be treated as architecturally promising but operationally unproven; the
implication for TSMO deployment is to use LLM-based predictors as one component of a hybrid
forecasting stack rather than as a standalone replacement for established models.

Our position on which of these directions is most promising for near-term TSMO practice is the
graph-encoder-with-LLM-head pattern, for three reasons. (i)~Graph and physics-informed encoders are
mature, validated, and aligned with transportation's actual dynamics; in this pattern the LLM contributes
semantic reasoning over a structured state rather than owning the numerical prediction. (ii)~Modular
swappability lets agencies retain validated forecasting components and upgrade the LLM layer
independently as foundation models evolve---a property the spatial-attention-injection and end-to-end
multimodal-foundation-model approaches lack, since they tie the prediction to a specific {LLM}
architecture. (iii)~This pattern naturally accommodates explainability, because the {LLM} head can
articulate a {GNN}'s signal in operator language. However, generating an explanation does not establish
its faithfulness to the underlying predictor. Counterfactual tests of LLM-generated explanations for
decision-tree models found persistent faithfulness gaps even when model logic was supplied
\citep{ColegadoJinHou2026FaithfulOrPlausible}, motivating explicit verification of explanations in the
proposed architecture. Spatial-prior attention modification and end-to-end
multimodal foundation models are scientifically more ambitious and likely set the longer-term frontier,
but they are not the architectures we would recommend agencies pilot first.

On the question of whether near-term deployment or continued methodological maturation should take
priority, the three roles in our framework have different readiness profiles. The Chatbot role is
deployable now under epistemic-safety guardrails (retrieval grounding, source citation, scope limits)
and offers immediate operator value at lower operational risk than controller-role
deployments. The Controller role should remain in
constrained pilot mode with operator-in-the-loop oversight; production-deployment claims such as
Traffic-{R1}~\citep{ZouEtAl2025TrafficR1} are encouraging but not yet independently verified, and the
safety-first doctrine in \S5.3 still has to be operationalized per-deployment. The Predictor role most
needs continued methodological maturation, because the operational metrics that matter to {TSMO}
(incident-onset detection, rare-event recall, decision-centric utility) are still poorly aligned with the
benchmark accuracy {LLM}-based predictors currently optimize. Pushing Predictor-role systems into
deployment before this alignment is built risks paying for systems that look strong on leaderboards
but miss the events that matter operationally.

\subsubsection{Benchmark accuracy vs.\ operational usefulness}

The third tension is evaluative. Most reviewed studies report benchmark-style metrics:
RMSE on traffic-forecasting datasets, success rates on prompt-response benchmarks, queue-length
reduction in SUMO microsimulation. Few report metrics that TSMO practitioners would typically recognize as
decision-relevant: incident-clearance time, person-throughput-per-unit-energy, fairness of diversion
across communities, agency-staff hours saved, or measurable change in network reliability under
disruption. This gap is structural: academic publication incentivizes leaderboard improvement, while
TSMO adoption requires evidence of \emph{operational utility}. \citet{GrigorevEtAl2025IncidentResponse}
build an explicit benchmark of real-world traffic-incident-management decisions and evaluate frontier
LLMs against expert-aligned response plans---one of the few works in the corpus that aligns LLM
evaluation with FHWA-style TSMO workflows. The field needs more such benchmarks before claims of
Controller-role performance translate from simulation evidence to deployment evidence; until that
alignment is built, strong benchmark results will continue to overstate operational readiness.

\subsubsection{Operationalizing the three safety doctrines}

The three structural tensions above clarify why each role of the framework requires a
distinct safety posture, but they do not yet say what an agency or deployer should actually \emph{do}.
This subsection develops each doctrine introduced in Section~1 (epistemic, calibration, and operational
safety) into a working specification: the failure mode it prevents, auditable verification criteria, and
a recommended design pattern. Table~\ref{tab:safety-doctrines} summarizes the framework.

\begin{table*}[!t]
\small\sf\centering
\caption{Operationalization of the three safety doctrines introduced in Section~1. Each doctrine
maps to a specific role, names the failure mode it prevents, and specifies auditable verification
criteria and a recommended design pattern. The criteria are designed to be checkable from
\emph{outside the model}---by an auditor reading the deployment configuration and operational
outputs---rather than requiring access to model weights or training data, which is what makes the
framework usable for public-sector procurement and accountability.\label{tab:safety-doctrines}}
\begin{tabularx}{\textwidth}{L{0.15\textwidth} Y Y Y}
\toprule
Doctrine (role) & Failure mode prevented & Auditable verification criteria & Recommended design pattern \\
\midrule
\textbf{Epistemic safety} \newline (Chatbot role) &
Hallucinated procedure, fact, or citation misleads an operator under time pressure &
Every output claim traces to a retrievable source the operator can verify; the system refuses or defers when sources are unavailable; outputs are scoped to a domain the operator can validate; evaluation: citation-accuracy rate on a held-out set, refusal-rate on out-of-corpus queries, operator-verifiability of cited sources &
Retrieval-augmented generation with source-citation requirement; scope-limited prompt schemas; refuse-on-uncertainty protocols; logged provenance for every output \\
\addlinespace
\textbf{Calibration safety} \newline (Predictor role) &
Overconfident forecast misallocates operator response resources or attention &
Confidence is exposed in operationally interpretable units (probability intervals, named tiers, not raw logits); calibration is verified against historical accuracy at the stated confidence level; out-of-distribution inputs trigger confidence downgrade; evaluation: expected calibration error (ECE), prediction-interval coverage, OOD-detection precision/recall, reliability-diagram fit on operational data &
Explicit prediction intervals over operationally meaningful quantities; calibrated confidence outputs (e.g., temperature-scaled or conformal); OOD detection on the input distribution; uncertainty-aware decision-support framing rather than point predictions \\
\addlinespace
\textbf{Operational safety} \newline (Controller role) &
Constraint-violating action creates a real-world hazard (phase conflict, missed clearance interval, unsafe maneuver) &
Constraint enforcement is architecturally downstream of {LLM} reasoning (a validated rule layer that cannot be bypassed by malformed {LLM} output); fail-safe defaults activate on rejected or malformed proposals; high-consequence actions are gated by operator approval; evaluation: constraint-violation rate (target: zero by architectural construction), fail-safe-default activation rate, operator-override frequency and reasons &
{LLM}-as-proposer with a deterministic-rule-enforcer downstream; runtime safety monitors against formal constraint specifications; human-in-the-loop checkpoints for high-consequence decisions; logged decision trails for post-event audit \\
\bottomrule
\end{tabularx}
\end{table*}

Two design implications follow from this operationalization. First, the doctrines are
\emph{not interchangeable}: epistemic safety prevents false \emph{claims}, calibration safety prevents
miscommunicated \emph{uncertainty}, and operational safety prevents constraint-violating \emph{actions}.
A Chatbot-role system that satisfies epistemic safety (every claim cites a verifiable source) may still
fail calibration safety if it answers a forecasting question with a confident but uncalibrated guess;
a Controller-role system that satisfies operational safety (fail-safe defaults, deterministic enforcement
layers) may still fail epistemic safety if it explains its decisions to operators using hallucinated
rationales. Agencies deploying systems that span more than one role must verify the relevant doctrine
for each role the system touches, not just the dominant one.

Second, the verification criteria in Table~\ref{tab:safety-doctrines} are
\emph{externally auditable by design}: a procurement office or oversight body can check citation
accuracy without reading model weights, can measure calibration on held-out operational data without
the prompt template, and can inspect whether constraint enforcement is architecturally downstream of
the {LLM} by reading the deployment configuration. This auditability is what makes the framework usable
in public-sector accountability settings, where deployment without external verification mechanisms is
difficult to defend within current public-sector accountability frameworks, even when vendor assurances
about model quality are strong. The
practical reference architecture in Section~5.5 implements these patterns concretely.

\subsection{A practical TSMO reference architecture (deployable pattern)}
\noindent A pragmatic approach supported by the literature is LLM-as-operations-layer, not LLM-as-actuator.
The architecture below is a synthesis of operational patterns observed in the reviewed
literature rather than a normative design. The decision-support and validation layers (steps 3--4) reflect
evidence from \citet{GrigorevEtAl2025IncidentResponse}, who benchmark frontier LLMs
against expert-aligned incident-response actions and find that constrained, structured outputs are
required for operator alignment. The execution-layer separation (step 6) reflects \citet{ZouEtAl2025TrafficR1},
the only reviewed work that reports a production deployment, which retains deterministic signal-control
logic downstream of LLM reasoning, and is consistent with the safety-first doctrine articulated in
Section~5.3. The edge-feasibility constraint (steps 1 and 6) is grounded in \citet{Lee2024EdgeAISmartIntersection}
and the latency budgets discussed in Section~5.3. The human-oversight pattern (step 5) is grounded in
\citet{Ying2025BeyondWordsEvaluatingLLMTransportationPlanning}'s evaluation evidence that
LLM transportation outputs require human verification, and in \citet{Yu2025ModularAgents}'s
findings on operator interaction with LLM agents. The natural-language scenario-generation interface
demonstrated by \citet{Jeong2025AgentSUMO} suggests a concrete tooling pattern for the
continuous-evaluation layer (step 7).
\begin{enumerate}
\item Data ingestion \& perception: integrate structured sensors with unstructured reports; optionally use
multimodal perception for imagery/video.
\item State estimation \& prediction: produce near-term forecasts with uncertainty cues; identify risk
hotspots.
\item Decision support: generate a bounded set of candidate strategies (signal plan adjustments,
corridor coordination options, incident messaging choices), each tied to operational constraints
and objectives.
\item Validation layer: rule checks, constraint monitors, safety envelopes, and policy compliance
verification.
\item Human oversight: operator review/approval, with logging and post-event auditing.
\item Execution: deterministic, validated actuation logic runs on controllers or management systems.
\item Continuous evaluation: offline replay, scenario testing, and monitoring for distribution shift.
\end{enumerate}
Integrated simulation of traffic dynamics, communications, and human interaction provides an established
methodological foundation for transportation cyber-physical system evaluation \citep{HouEtAl2016SimulationCPS}.
Extending this approach to LLM-enabled TSMO could support joint testing of decision quality, communication
delays, and human oversight before field trials.

\section{Future Research Directions}

\noindent\textbf{Where the evidence base is currently weak.} The reviewed literature reveals
systematic gaps that should shape near-term research priorities. (i) Most controller-role studies are
simulation-only: of the works surveyed, only \citet{ZouEtAl2025TrafficR1} report a production
deployment, and that claim has not yet been independently verified through operational case studies.
(ii) Evaluation is fragmented: forecasting performance is typically reported on benchmark datasets rather
than operational metrics that matter to TSMO (incident-onset detection, rare-event accuracy,
decision-centric utility). (iii) Scope is uneven: chatbot-role applications are concentrated on traveler-facing
interfaces, leaving operator-facing decision support comparatively understudied. (iv) Multi-agency
coordination---a core TSMO challenge---is rare in the surveyed corpus; most work focuses on
single intersections, single corridors, or single agencies. (v) Public-sector accountability mechanisms
(logging, audit, post-event review) are widely acknowledged as required but rarely specified or evaluated.
(vi) The boundary between LLM-based components and broader transformer-based forecasting (see
Section~1 terminology) is often blurred in reported results, making it hard to attribute performance gains
to the LLM specifically.

\noindent Building on the synthesis and the evidence gaps above, the following research directions are high priority for publishable, deployable
TSMO systems. We rank them by what the framework and evidence base together
identify as most urgent: directions (1)--(3) follow directly from the structural tensions in Section~5.4
and the per-role readiness assessment in Section~5.4.2; directions (4)--(7) address supporting
infrastructure for those priorities:
\begin{enumerate}
\item \textbf{(Priority --- closes the Predictor-role evaluation gap):} Standardized TSMO benchmarks: create datasets and testbeds for rare events, incident onset, and disruption recovery, beyond average-day forecasting---without which the Predictor role cannot move from leaderboard accuracy to operational utility (Section~5.4.3).
\item \textbf{(Priority --- closes the Controller-role safety gap):} Constraint-aware action generation: integrate hard constraints and safety envelopes into LLM-driven decision support for signals and freeway operations, instantiating the operational-safety design pattern in Table~\ref{tab:safety-doctrines}.
\item \textbf{(Priority --- closes the Chatbot-role grounding gap):} Multimodal grounding for incident and work-zone operations: develop pipelines where outputs are traceable to evidence (sensor streams, images, reports) rather than free-form generation, instantiating the epistemic-safety design pattern in Table~\ref{tab:safety-doctrines}.
\item Uncertainty and risk communication: design predictor/controller outputs that quantify uncertainty in operationally interpretable ways (calibration-safety pattern).
\item Edge-feasible model ecosystems: evaluate smaller or specialized models for real-time deployment, and define when cloud inference is acceptable.
\item Fairness auditing for operational decision support: develop protocols and metrics that detect disparate impacts across communities and travel modes.
\item Governance and human factors: determine how operators interact with LLM copilots under stress, and design oversight workflows that reduce---not increase---cognitive burden.
\end{enumerate}

\section{Conclusion}
\noindent This narrative review examined the \emph{differentiating} roles of large language
models in transportation from the infrastructure-operator perspective rather than the autonomous-vehicle
research agenda. The literature supports a three-role taxonomy---\textbf{Chatbot}, \textbf{Predictor},
and \textbf{Controller}---organized by depth of operational coupling, with the three roles describing
complementary deployment modes that coexist in current practice rather than a deterministic
developmental sequence.

The synthesis advances three contributions a reader should take away. First, each role
is governed by a distinct \emph{safety doctrine}---epistemic, calibration, and operational
safety---requiring different verification approaches; Table~\ref{tab:safety-doctrines} operationalizes
each doctrine with auditable criteria that a procurement office or oversight body can check without
model-internals access, which is what makes the framework usable for public-sector accountability.
Second, three structural tensions pervade the literature (Section~5.4) and appear to require
architectural separation rather than prompting or scale improvements alone: LLM-as-proposer with
deterministic enforcement downstream. Third, the evidence base is uneven---only two of the
66~reviewed studies report real-world deployment or operational case-study evaluation---which implies a calibrated readiness
profile: the Chatbot role is deployable now under epistemic-safety guardrails, the Controller role
belongs in constrained pilot mode, and the Predictor role most needs continued methodological
maturation before deployment.

The path to publishable and deployable TSMO systems requires pairing LLM
capabilities with the operational realities of public infrastructure: safety-first constraints, latency
limits, reliability requirements, governance frameworks, and equity obligations. The promise is
significant---but it will be realized only if integration is engineered with accountability as a primary
design requirement, not as a downstream patch.

% --- Required TRR statements (after Conclusion, before References) ---

\section*{Author Contributions}
The authors confirm contribution to the paper as follows: study conception and design: Iman Reihanian, Yunfei Hou, and Guoyuan Wu; literature search and data collection: Iman Reihanian; analysis and interpretation of results: Iman Reihanian, Yunfei Hou, and Guoyuan Wu; draft manuscript preparation: Iman Reihanian. All authors reviewed the results and approved the final version of the manuscript.

\section*{Declaration of Conflicting Interests}
The authors declared no potential conflicts of interest with respect to the research, authorship, and/or publication of this article.

\section*{Funding}
This work was supported by the National Science Foundation (NSF) under Grant No. 2524227 and by the William and Barbara Leonard Transportation Center at California State University, San Bernardino.

\section*{Data Availability Statement}
This is a narrative review; no new empirical datasets were generated. The annotated bibliography of the
66 reviewed studies and the author classifications used in Table~\ref{tab:corpus-stats} and
Table~\ref{tab:systems-overview} are available from the corresponding author on reasonable request.

\section*{AI Use Disclosure}
Generative AI tools were used as writing aids to support clarity and organization. All content decisions,
scope decisions, and scholarly responsibility remain with the authors.

\bibliographystyle{TRRauthordate}
\bibliography{references}

\end{document}